\pdfoutput=1
\documentclass[11pt]{article}
\usepackage[preprint]{acl}
\usepackage{times}
\usepackage{latexsym}
\usepackage[T1]{fontenc}
\usepackage[utf8]{inputenc}
\usepackage{microtype}
\usepackage{booktabs}
\usepackage{array}
\usepackage{amsmath,amssymb}
\usepackage{graphicx}
\usepackage{tikz}
\usetikzlibrary{shapes.geometric, arrows.meta, positioning, fit}
\newcolumntype{L}[1]{>{\raggedright\arraybackslash}p{#1}}

\title{Deriving Actionable Insights from Hybrid Enterprise Data: \\ An LLM-Augmented Analytics Framework at Production Scale}

\author{Anantharaman Janakiraman \\
  Expedia Group \\
  \texttt{ajanakiraman@expediagroup.com}}

\begin{document}
\maketitle

\begin{abstract}
Enterprise conversational data is hybrid: unstructured transcripts arrive attached to structured business metadata, and analysts ask questions that need both. We present a framework that answers such questions by extracting structure offline instead of retrieving text at query time. A batch pipeline applies schema-constrained large language model (LLM) analyses to every conversation and stores the outputs as typed columns in a versioned, contract-governed dataset. At query time an LLM classifier maps a free-form question to analyses and filters, a data engine computes every statistic exactly, and the LLM narrates the numbers it is given. The framework also routes questions to constrained SQL generation over an enterprise warehouse and to hierarchical email analysis, and includes an adaptive semantic retrieval layer. In a production deployment over 1.59 million business conversations, the classifier selected the correct analysis for 93.9\% of 99 real user questions, and 99.2\% of 3{,}595 numeric claims in generated answers were traceable to engine-computed statistics, against 40.7\% when the same claims were checked against the prompts of other queries. Median server response time was 56 seconds. The accuracy of the offline extractions and the end-to-end usefulness of answers are not evaluated here; we state what those evaluations require.
\end{abstract}

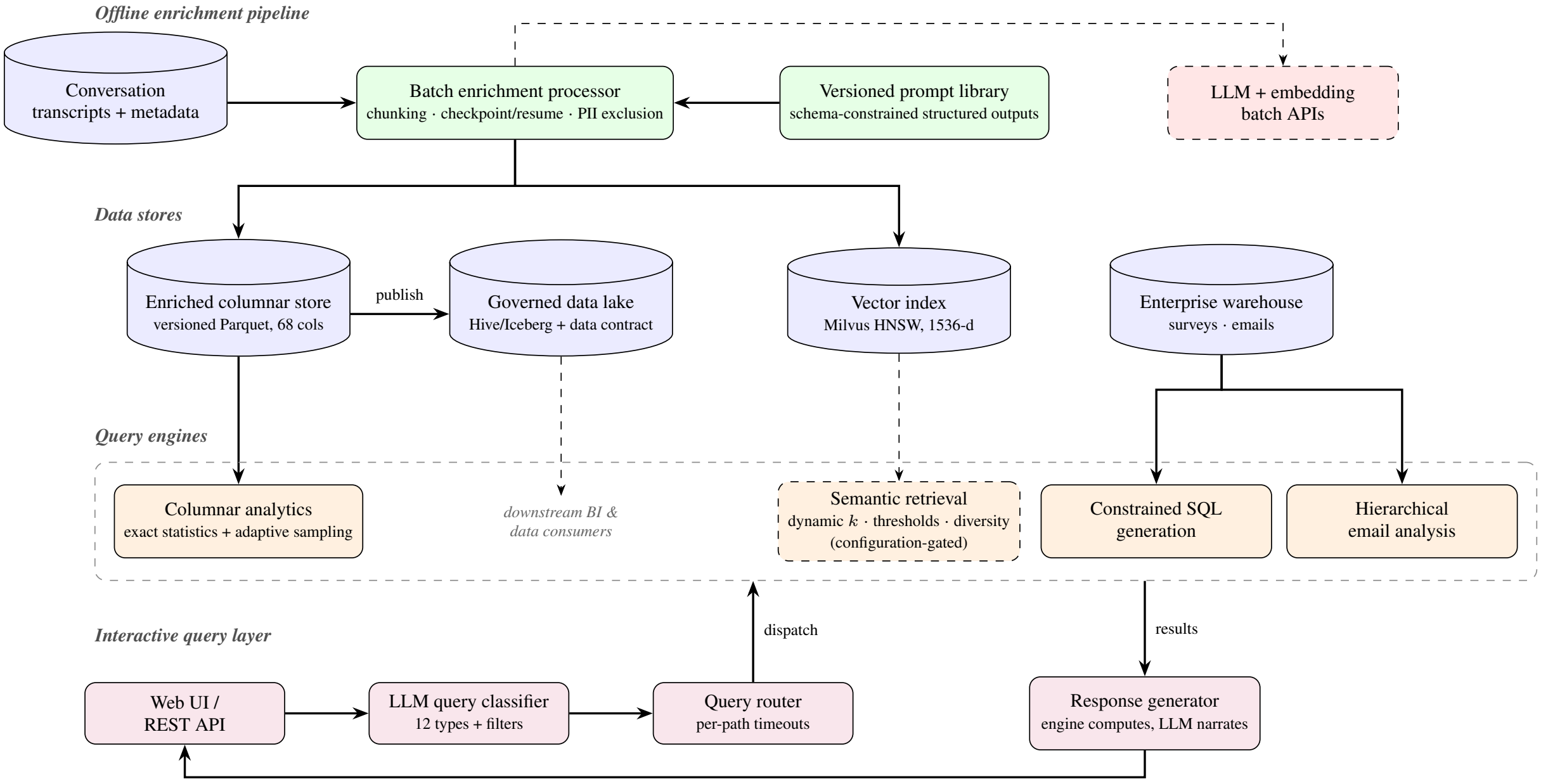
\begin{figure*}[t]
\centering
\resizebox{\textwidth}{!}{%
\begin{tikzpicture}[
    box/.style={rectangle, draw, rounded corners, minimum width=3.0cm, minimum height=0.95cm, align=center, font=\scriptsize},
    smallbox/.style={rectangle, draw, rounded corners, minimum width=2.6cm, minimum height=0.8cm, align=center, font=\scriptsize},
    db/.style={cylinder, draw, shape border rotate=90, aspect=0.22, minimum width=2.9cm, minimum height=1.15cm, align=center, font=\scriptsize},
    arrow/.style={-{Stealth[scale=0.9]}, thick},
    dasharrow/.style={-{Stealth[scale=0.9]}, dashed},
    band/.style={font=\scriptsize\bfseries\itshape, text=black!70}
]
\node[band, anchor=west] at (-0.4, 1.15) {Offline enrichment pipeline};
\node[db,  fill=blue!8]  (raw)     at (0.0, 0)  {Conversation\\transcripts + metadata};
\node[box, fill=green!10] (proc)   at (5.2, 0)  {Batch enrichment processor\\ \tiny chunking $\cdot$ checkpoint/resume $\cdot$ PII exclusion};
\node[box, fill=green!10] (prompts) at (10.4, 0) {Versioned prompt library\\ \tiny schema-constrained structured outputs};
\node[box, fill=red!10, dashed] (api) at (15.2, 0) {LLM + embedding\\batch APIs};

\draw[arrow] (raw) -- (proc);
\draw[arrow] (prompts) -- (proc);
\draw[dasharrow] (proc.north) -- ++(0,0.55) -| (api.north);

\node[band, anchor=west] at (-0.4, -1.45) {Data stores};
\node[db, fill=blue!8]  (parquet) at (1.6,  -2.75) {Enriched columnar store\\ \tiny versioned Parquet, 68 cols};
\node[db, fill=blue!8]  (lake)    at (5.8,  -2.75) {Governed data lake\\ \tiny Hive/Iceberg + data contract};
\node[db, fill=blue!8]  (vindex)  at (10.2, -2.75) {Vector index\\ \tiny Milvus HNSW, 1536-d};
\node[db, fill=blue!8]  (wh)      at (14.4, -2.75) {Enterprise warehouse\\ \tiny surveys $\cdot$ emails};

\draw[arrow] (proc.south) -- ++(0,-0.6) -| (parquet.north);
\draw[arrow] (proc.south) -- ++(0,-0.6) -| (vindex.north);
\draw[arrow] (parquet) -- node[above, font=\tiny]{publish} (lake);

\node[band, anchor=west] at (-0.4, -4.35) {Query engines};
\node[box, fill=orange!12] (eng1) at (1.6,  -5.45) {Columnar analytics\\ \tiny exact statistics + adaptive sampling};
\node[box, fill=orange!12, dashed] (eng2) at (10.2, -5.45) {Semantic retrieval\\ \tiny dynamic $k$ $\cdot$ thresholds $\cdot$ diversity\\ \tiny (configuration-gated)};
\node[box, fill=orange!12] (eng3) at (13.55, -5.45) {Constrained SQL\\generation};
\node[box, fill=orange!12] (eng4) at (16.75, -5.45) {Hierarchical\\email analysis};

\draw[arrow] (parquet) -- (eng1);
\draw[dasharrow] (vindex)  -- (eng2);
\draw[arrow] (wh.south) -- ++(0,-0.45) -| (eng3.north);
\draw[arrow] (wh.south) -- ++(0,-0.45) -| (eng4.north);
\node[font=\tiny\itshape, text=black!60, align=center] (bi) at (5.8, -5.45) {downstream BI \&\\data consumers};
\draw[dasharrow] (lake) -- (bi);

\node[draw=black!45, dashed, rounded corners, inner sep=7pt,
      fit=(eng1)(eng2)(eng3)(eng4)] (engines) {};

\node[band, anchor=west] at (-0.4, -6.95) {Interactive query layer};
\node[smallbox, fill=purple!10] (ui)       at (0.9,  -7.95) {Web UI /\\REST API};
\node[smallbox, fill=purple!10] (classify) at (4.6,  -7.95) {LLM query classifier\\ \tiny 12 types + filters};
\node[smallbox, fill=purple!10] (router)   at (8.3,  -7.95) {Query router\\ \tiny per-path timeouts};
\node[box,      fill=purple!10] (resp)     at (13.4, -7.95) {Response generator\\ \tiny engine computes, LLM narrates};

\draw[arrow] (ui) -- (classify);
\draw[arrow] (classify) -- (router);
\draw[arrow] (router.north) -- node[right, font=\tiny]{dispatch} (engines.south -| router.north);
\draw[arrow] (engines.south -| resp.north) -- node[right, font=\tiny]{results} (resp.north);
\draw[arrow] (resp.south) -- ++(0,-0.35) -| (ui.south);
\end{tikzpicture}%
}
\caption{Framework architecture, organized as four horizontal bands. The offline pipeline enriches raw conversations with schema-constrained LLM analyses and embeddings via batch APIs, materializes them into a versioned columnar store and vector index, and publishes the result to a governed data lake. At query time, an LLM classifier and a router dispatch each question to one or more execution engines; the response generator combines exactly computed statistics with LLM narrative synthesis. Dashed elements denote external API calls; the semantic-retrieval engine is likewise drawn dashed because it executes within the columnar path and is configuration-gated (Section~\ref{sec:retrieval}).}
\label{fig:arch}
\end{figure*}

\section{Introduction}
\label{sec:intro}

Enterprises accumulate conversational data (sales calls, support interactions, partner meetings) alongside structured operational records. A single account-management call carries a transcript, but also a region, a partner segment, a service tier, opportunity counts, and conversion outcomes. The questions business users ask cut across both: \emph{``What are the main pricing objections from luxury properties in Asia-Pacific, and how did they trend after the fee change?''} requires understanding text, filtering on structured attributes, and exact aggregation over every matching conversation.

Existing approaches each cover part of this question. Text-to-SQL systems aggregate exactly but cannot see sentiment or objections inside a transcript. Retrieval-augmented generation (RAG) reads text, but it answers from a handful of retrieved passages, whereas this question is about every matching conversation in the corpus, and a prevalence estimated from excerpts is not a statistic. Query-time LLM operators can express the question, but they invoke the model inside each query plan, so interactive use over millions of records depends on how far that cost can be optimized away. Around these sit requirements that a deployed system cannot defer: cost at corpus scale, handling of personally identifiable information (PII), credential isolation, data governance, and model turnover.

This paper presents a framework built on a different division of work. An offline pipeline applies a fixed set of schema-constrained LLM analyses to every conversation once and stores each output as a typed column beside the structured metadata. Most analytical questions then reduce to filters and group-bys over those columns. At query time the LLM has two bounded jobs: it classifies the question and extracts filters, and it writes the narrative around statistics that the data engine has already computed. It is never asked to count.

The framework is instantiated in a production system at a large global online travel platform that analyzes business-to-business conversations between account managers and lodging partners. The deployment grew from a 200-conversation prototype in September 2025 to 1{,}590{,}076 conversations in August 2026 (Table~\ref{tab:growth}).

The paper makes five contributions. First, we present a \emph{dual-modality data model} (Section~\ref{sec:model}) in which LLM analyses are schema-constrained columns of the same record as the structured attributes, published to a governed data lake under a versioned data contract so that they are reusable outside the application that produced them. Second, we describe a \emph{batch enrichment pipeline} (Section~\ref{sec:enrichment}) on provider batch interfaces, with conservative request chunking, chunk-level checkpoint and resume, and guardrail-aware processing that turns PII rejections into auditable exclusions. Third, we introduce an \emph{adaptive semantic retrieval layer} (Section~\ref{sec:retrieval}) whose result sizing, similarity thresholds, diversity-aware selection, and context budgeting adapt to corpus size and query type. Fourth, we develop a \emph{federated natural-language query layer} (Section~\ref{sec:query}) that classifies questions into twelve types, extracts filters against the dataset's own vocabulary, and routes execution across the enriched columnar store, constrained SQL generation over the enterprise warehouse, and hierarchical email analysis, with statistics computed by the engine and narration left to the LLM. Fifth, we report a \emph{production evaluation} (Section~\ref{sec:eval}) of the query-time language components on real user questions, with confidence intervals, a sensitivity analysis of the reference labels, and a control for the grounding metric.

The evaluation supports three claims. An LLM classifier grounded in the dataset's vocabulary selects the correct analysis for open-ended production questions (93.9\% of 99; 95\% interval 87.4--97.2). Separating computation from narration keeps generated numbers traceable to engine output (99.2\% of 3{,}595 numeric claims, against 40.7\% under a mismatched-prompt control). And the production workload over this corpus is dominated by aggregate questions that the enriched columns answer without live retrieval. The evaluation does not measure how accurate the offline extractions are, nor how useful complete answers are to their readers; Section~\ref{sec:eval} and the Limitations section state what is missing and what measuring it would take.

\begin{table*}[t]
\centering
\small
\setlength{\tabcolsep}{4pt}
\begin{tabular}{L{3.4cm}L{2.8cm}L{2.5cm}L{2.6cm}L{3.0cm}}
\toprule
\textbf{Approach} & \textbf{When the LLM runs} & \textbf{Access to text content} & \textbf{Aggregates} & \textbf{What persists between queries} \\
\midrule
Text-to-SQL \citep{pourreza2023dinsql,lei2025spider2} & Query time, to write SQL & None & Exact, by the database & Nothing \\
\addlinespace
RAG \citep{lewis2020rag,asai2023selfrag} & Query time & Retrieved passages & Not computed; inferred from passages & Passage index \\
\addlinespace
GraphRAG \citep{edge2024graphrag} & Indexing and query time & Community summaries & Summarized, not counted & Entity graph and summaries \\
\addlinespace
LLM operators in plans \citep{patel2025lotus,liu2025palimpzest,shankar2025docetl,biswal2025tag} & When the plan executes & Per-row operators & Engine and LLM operators & Plan outputs \\
\addlinespace
ScaleDoc \citep{zhang2026scaledoc} & Offline, then proxy model and LLM online & Predicates over documents & Not the target & Latent document representations \\
\addlinespace
This work & Offline extraction; narration at query time & Typed analysis columns & Exact, by the data engine & Versioned, contract-governed columns \\
\bottomrule
\end{tabular}
\caption{Positioning relative to neighboring approaches, as characterized in the cited publications. The rows differ mainly in when the model runs and in what is kept between queries.}
\label{tab:comparison}
\end{table*}

\section{Related Work}
\label{sec:related}

The closest line of work treats LLM calls as data-processing operators. Semantic operators extend the relational model with natural-language filters, joins, aggregations, and rankings, implemented in LOTUS with optimizations that carry statistical accuracy guarantees \citep{patel2025lotus}. Palimpzest lets programmers state AI-powered analytical queries declaratively and optimizes each plan over runtime, monetary cost, and output quality \citep{liu2025palimpzest}. DocETL optimizes declarative document-processing pipelines through agent-driven rewriting and evaluation \citep{shankar2025docetl}, and Aryn plans and executes natural-language analytics over large collections of unstructured documents \citep{anderson2025aryn}. Table-augmented generation (TAG) frames question answering over databases as query synthesis, query execution, and answer generation, and reports that standard methods, text-to-SQL and RAG among them, answer no more than 20\% of its benchmark queries correctly \citep{biswal2025tag}. These systems share our premise that neither SQL generation nor retrieval alone covers analytical questions over text. They differ from our framework in when the model runs. Their operators execute inside a query plan, so model cost recurs with each query and is contained by optimization. We run a fixed set of extractions once per record, store the results as columns, and answer later questions with ordinary dataframe operations.

Two systems are closer still in moving work offline. EVAPORATE uses LLMs to turn semi-structured documents into queryable tables and studies the cost and quality tradeoff between direct extraction and LLM-synthesized extraction code \citep{arora2023evaporate}. ScaleDoc splits LLM predicate evaluation into an offline phase that generates a semantic representation for each document and an online phase in which a lightweight proxy model filters most documents and forwards the ambiguous ones to the LLM \citep{zhang2026scaledoc}. Our offline phase produces typed, human-readable analysis records instead of latent representations, which is what permits exact aggregation, publication under a data contract, and row-level audit against the source transcript. Neither line of work addresses the operational side of running extraction through batch interfaces over months (resumable state, guardrail rejections, model turnover), which Section~\ref{sec:enrichment} covers.

The enrichment step is LLM annotation at corpus scale. Early evidence that LLM labels can substitute for human labels at lower cost \citep{wang2021gpt3label} has grown into the literature surveyed by \citet{tan2024annotation}, who identify the assessment of LLM-generated annotations as a problem in its own right. Our framework inherits that problem. It contributes mechanisms that make annotation quality auditable (typed outputs stored beside their source under versioned prompts), but we do not yet report extraction accuracy.

Text-to-SQL systems translate questions into executable queries \citep{zhong2017seq2sql,rajkumar2022evaluating,pourreza2023dinsql,dong2023c3,li2023bird}. Spider~2.0 shows how far enterprise settings remain from solved: on 632 real workflow problems, the authors' agent framework with a frontier model solves 21.3\% \citep{lei2025spider2}. This motivates two choices here. SQL generation is one execution route among several, not the interface, and it runs behind guardrails enforced outside the model. Text-to-SQL also cannot answer questions about the content of transcripts unless that content has first been extracted into columns, which is the step our pipeline supplies.

Retrieval-augmented generation grounds a model's answer in retrieved passages \citep{lewis2020rag,karpukhin2020dpr,izacard2021fid,asai2023selfrag}. It is designed for questions whose answer is contained in a small number of passages. The questions our users ask concern the corpus as a whole (which objections are most common, how sentiment differs by region), and \citet{edge2024graphrag} observe that RAG fails on such global questions because they are summarization tasks, not retrieval tasks. Their GraphRAG answers them by generating community summaries over an entity graph ahead of time; we generate typed analysis columns ahead of time, which additionally yields exact counts. For this reason we do not treat RAG as a competing baseline for aggregate questions. Retrieval appears in our framework in a narrower role, supplying transcript excerpts that illustrate an answer (Section~\ref{sec:retrieval}). That layer uses a purpose-built vector database with HNSW indexing \citep{wang2021milvus,malkov2020hnsw}; GPU similarity search \citep{johnson2019faiss} and late-interaction retrieval \citep{khattab2020colbert} are alternatives at the same layer. The email route of Section~\ref{sec:sql} follows the decompose-and-aggregate pattern of recursive summarization \citep{wu2021recursively}.

Table~\ref{tab:comparison} summarizes these positions along the axes that distinguish them: when the model runs, how text content is reached, who computes aggregates, and what persists between queries.

\begin{table*}[t]
\centering
\small
\setlength{\tabcolsep}{5pt}
\begin{tabular}{L{6.6cm}L{6.6cm}l}
\toprule
\textbf{Failure mode of the underlying tools} & \textbf{Design choice} & \textbf{Section} \\
\midrule
Synchronous LLM interfaces are rate-limited and charged at full list price, which does not reach millions of records. & Batch-first enrichment at half of synchronous list price. & \ref{sec:batch} \\
\addlinespace
A batch job fails as a unit, so an oversized request file or a single flagged conversation fails every request in it. & Chunk caps well below provider limits; rejected conversations move to an auditable exclusion list and the chunk is resubmitted. & \ref{sec:batch}, \ref{sec:guardrail} \\
\addlinespace
Enrichment campaigns run for days and cannot restart from the beginning after a crash. & Chunk-level checkpoint and resume. & \ref{sec:batch} \\
\addlinespace
Analyses accumulate over months and across model generations. & Schema-constrained outputs, with model provenance recorded per dataset version. & \ref{sec:versioning} \\
\addlinespace
A model that estimates statistics from excerpts produces numbers that cannot be trusted. & The data engine computes every statistic; the LLM narrates. & \ref{sec:stats} \\
\addlinespace
Broad comparative questions exhausted context limits and worker memory. & Adaptive stratified sampling, and a guard on the number of analysis types per question. & \ref{sec:classify}, \ref{sec:stats} \\
\addlinespace
A security review required that the application not hold warehouse credentials. & A separate query-execution service that alone holds them. & \ref{sec:sql} \\
\bottomrule
\end{tabular}
\caption{Design choices and the failure modes that motivate them.}
\label{tab:rationale}
\end{table*}

\section{Framework Overview and Data Model}
\label{sec:model}

The framework comprises four layers (Figure~\ref{fig:arch}): an \emph{offline enrichment pipeline} that transforms raw conversations into an enriched, versioned columnar dataset; \emph{data stores} (the columnar store, a vector index, the governed data lake, and the pre-existing enterprise warehouse); \emph{query execution engines}; and an \emph{interactive query layer} that classifies and routes natural-language questions. Each main design choice answers a concrete failure mode of the tools the system is built on, and Table~\ref{tab:rationale} lists them.

\subsection{Hybrid records}

A hybrid record $r$ is a tuple $(S, T, A)$ where $S = \{s_1, \ldots, s_m\}$ is the set of structured attributes (categorical, numerical, temporal), $T$ is the unstructured text content, and $A = \{a_1, \ldots, a_k\}$ is the set of LLM-generated analyses stored as structured JSON objects. Each analysis type $a_i$ conforms to a prompt-specified output structure $\sigma_i$ defining required fields, types, and value ranges; for example, the sentiment analysis produces an overall label from a fixed enumeration, a numeric score, and arrays of positive and negative aspects. Because every $a_i$ is structured, extracted insights participate in filtering and aggregation exactly like native columns: \emph{average sentiment by region} is an ordinary group-by, and \emph{conversations containing pricing objections} is an ordinary predicate, with no text analysis at query time.

In the production instantiation, the analytical store carries 68 columns per conversation. The structured attributes include geographic region and super-region, partner segment, property type, service tier, team, call-duration and talk-ratio metrics, and opportunity counts and values. The current dataset version holds seventeen analysis types (Section~\ref{sec:versioning}).

\subsection{Insights as governed data products}
\label{sec:dataproducts}

Enrichment outputs do not remain internal to the application. The enriched dataset is published to the enterprise data lake as an external table of 60 columns (29 string and 27 double-precision columns plus integer, boolean, and timestamp fields, including eight JSON analysis columns), stored as Parquet on object storage, registered under a versioned enterprise \emph{data contract} at the highest quality tier, and mirrored to an Apache Iceberg table.

Two consequences follow. Any BI tool or downstream team can join conversation-level LLM insights against other enterprise data without touching the application, so the pipeline produces a governed data product of which the interactive application is one consumer. And because each analysis is a typed column stored beside the transcript it was derived from, any field can be checked against its source by sampling rows, which is the property an extraction-quality audit needs.

\section{Offline Enrichment Pipeline}
\label{sec:enrichment}

\subsection{Batch-first processing and state management}
\label{sec:batch}

Synchronous LLM interfaces charge full per-token price and are bound by rate limits. The framework instead submits all analysis and embedding work through the provider's batch interface, which prices requests at 50\% of synchronous list price in exchange for a 24-hour completion window.\footnote{\url{https://platform.openai.com/docs/guides/batch}} The processor prepares JSON-Lines request files and chunks them conservatively, with caps set well under the provider's limits of 50{,}000 requests and 200\,MB per file and chunk sizes estimated from a ten-request sample. Table~\ref{tab:batchparams} lists the operative parameters. Completed embedding batches are streamed into the vector index with one-time deduplication.

A 24-hour completion window means that realistic enrichment campaigns span days, which makes crash recovery a first-order requirement. A state manager persists a session file after every mutation, recording each chunk's provider job identifier, request count, and status; re-running in resume mode skips any chunk already submitted or completed. Job status is polled at a fixed interval, and transient rate-limit and authentication errors during file upload, job creation, status checks, and result download are retried with exponential backoff. As one production example, a single enrichment session recorded sentiment analysis in ten chunks (46{,}748 requests) alongside thirty embedding chunks of 19{,}023 requests each (approximately 570{,}690 embedding requests).

\begin{table}[t]
\centering
\small
\begin{tabular}{lr}
\toprule
\textbf{Parameter} & \textbf{Value} \\
\midrule
Analysis chunk: max requests & 25{,}000 \\
Analysis chunk: max file size & 50\,MB \\
Embedding chunk: max requests & 48{,}000 \\
Embedding chunk: max file size & 95\,MB \\
Completion window & 24\,h \\
Status poll interval (fixed) & 60\,s \\
Transcript cap per request & 8{,}000 chars \\
Max output tokens & 4{,}096 \\
Embedding dimensionality & 1{,}536 \\
Vector-index insertion batch & 2{,}000 vectors \\
\bottomrule
\end{tabular}
\caption{Operative batch-pipeline parameters. Chunk caps are deliberate buffers under the provider's limits of 50{,}000 requests and 200\,MB per file. Outputs are requested in native JSON mode.}
\label{tab:batchparams}
\end{table}

\subsection{Guardrail rejections as auditable exclusions}
\label{sec:guardrail}

The internal LLM gateway applies PII and payment-card guardrails to all traffic. A batch job that contains one rejected request fails as a whole. When this happens, the processor parses the offending request out of the failure, records that conversation in a persistent exclusion list together with the rejection reason, and resubmits the chunk without it.

In the session described above, 1{,}198 conversations were excluded, all flagged by the proactive PII filter. Treating a rejection as a recorded exclusion instead of a failure is what allows multi-day campaigns over heterogeneous real-world data to converge, and the exclusion list doubles as an audit record of what the models were never shown.

\subsection{Versioned prompts and dataset versions}
\label{sec:versioning}

Every LLM interaction is defined by a versioned YAML prompt with metadata, system instructions, variable templates, and an expected output structure, loaded through a central prompt manager and validated against a prompt-file schema. The pipeline described here produces eight analysis types: seven core analyses (sentiment, objections, topics, talking points, support issues, conversation flow, and opportunity pitch) and a composite PIE score (partner value, experience effort, tone, and an overall score). The production dataset carries nine further types (sales-behavior, product-context, and signal-extraction analyses, and six domain-specific scoring analyses) that separately maintained pipelines write into the same record structure, which is how seventeen analysis types come to coexist in the current version. The interactive application excludes the six scoring types when it loads the dataset.

Newly enriched conversations are merged into the production dataset by union and deduplication on conversation identifier, and each merge produces an immutable, dated version with recorded statistics (Table~\ref{tab:growth}). Because the corpus is enriched over months, its analyses span more than one model generation. Each version's metadata therefore records the model provider (nine of the 74 versions are recorded as \emph{mixed}), and the schema constraints of Section~\ref{sec:model} keep analyses from different generations comparable in form. Re-enriching millions of conversations at every model upgrade is uneconomical; recorded provenance is the practical compromise.

\section{Adaptive Semantic Retrieval}
\label{sec:retrieval}

To support semantic queries, transcript segments are embedded with a 1536-dimensional text-embedding model and stored in a vector database \citep{wang2021milvus} under an HNSW index \citep{malkov2020hnsw} with cosine similarity ($M{=}8$, $\mathrm{efConstruction}{=}64$; search-time $ef = \min(1024, 2k)$). Each segment inherits its parent record's structured attributes, enabling filtered similarity search of the form
\[
\begin{aligned}
\mathrm{Search}(q, F, k) = \mathrm{top}\text{-}k \{\, r :\ & \cos(\mathbf{e}_r, \mathbf{e}_q) \ge \tau \\
& \wedge\ F(S_r) \,\},
\end{aligned}
\]
where $F$ is a predicate over structured attributes and $\tau$ a similarity threshold. In this framework retrieval never computes an answer. Statistics come from the columnar engine (Section~\ref{sec:stats}); retrieval supplies transcript excerpts that illustrate them and serves specific-conversation lookups. The layer is configuration-gated and executes within the columnar path. It was not active in the deployment during the evaluation period of Section~\ref{sec:eval}; the measurement reported in this section was recorded while it was in operation. Static retrieval parameters serve this role poorly, so the layer adapts along four axes.

The first axis is \emph{dynamic result sizing}. The base retrieval count $k_0$ scales with corpus size $n$: 15 for $n \le 10^3$, 25 for $n \le 10^4$, 50 for $n \le 10^5$, and $\min(100,\ 50\log_{10}(n/10^5) + 50)$ beyond. A multiplier per query type then adjusts coverage, from 2.5 for opportunity analysis down to 0.5 for specific-record lookup (Table~\ref{tab:taxonomy}). Weakly filtered queries, which need broader coverage, are widened further (by 1.5 with no filters and 1.2 with one or two), and queries with explicit comparison dimensions receive an additional factor of 1.5. The result is bounded by $[10, \min(200, n/5)]$ and by the token budget below. The engine oversamples threefold, capped at 500 candidates, before quality filtering.

The second axis is \emph{distribution-aware thresholding}. Each query type carries a base threshold (Table~\ref{tab:taxonomy}), and at run time the threshold adapts to the observed score distribution: when the top score exceeds 0.85, the threshold tightens to $\max(\tau_{\mathrm{base}},\ 0.8\cdot\overline{s})$; when it falls below 0.65, it relaxes to $\min(\tau_{\mathrm{base}},\ 0.7\cdot\overline{s})$, where $\overline{s}$ is the mean candidate score. This guards against empty results on hard queries and noise on easy ones.

The third axis is \emph{diversity-aware selection}. To avoid returning fifty near-identical conversations from one market, selection proceeds in two greedy passes over the oversampled candidates. The first pass admits candidates whose combination of super-region, property type, team, and segment has not yet been selected; the second fills remaining slots in score order. Comparative queries instead allocate slots evenly across the compared groups.

The fourth axis is \emph{dynamic context budgeting}. The framework models the token cost of a retrieved record as $c = c_{\mathrm{meta}} + g \cdot c_{\mathrm{seg}}$, with $c_{\mathrm{meta}}{=}50$ and $c_{\mathrm{seg}}{=}80$ for each of its $g$ segments (about 290 tokens for a typical three-segment record). Prompt scaffolding (2{,}000 tokens) and the payload of any requested analysis columns, estimated per analysis type because these payloads can reach tens of thousands of tokens, are charged once as shared overhead and not per record. When dynamic estimation first replaced a fixed estimate of 500 tokens per record, at a 43{,}000-token retrieval budget and with analysis overhead then charged per record (about 490 tokens for a three-segment record), it admitted 87 records where the fixed estimate admitted 50, a 74\% increase in usable context per query. The current deployment allocates 70\% of a 217{,}000-token request budget to retrieved context, under a rate limit of 122{,}000 tokens per minute with a 0.85 safety factor.

\begin{table}[t]
\centering
\small
\begin{tabular}{lcc}
\toprule
\textbf{Query type} & \textbf{$k$ mult.} & \textbf{Base $\tau$} \\
\midrule
Opportunity-pitch analysis & 2.5 & 0.50 \\
Objection analysis & 2.0 & 0.55 \\
Talking-point analysis & 2.0 & 0.55 \\
Support-issue analysis & 2.0 & 0.55 \\
Comparative analysis & 2.0 & 0.55 \\
Sentiment analysis & 1.5 & 0.60 \\
General insight & 1.5 & 0.60 \\
Statistical query & 1.0 & 0.65 \\
Other & 1.0 & 0.60 \\
Specific conversation & 0.5 & 0.75 \\
\bottomrule
\end{tabular}
\caption{Query taxonomy with retrieval multipliers and base similarity thresholds. Two further types (dataset metadata and greeting) bypass retrieval entirely.}
\label{tab:taxonomy}
\end{table}

\section{Federated Natural-Language Query Processing}
\label{sec:query}

\subsection{Classification and routing}
\label{sec:classify}

Users type free-form questions; nothing is templated. Each question is classified by an LLM with JSON output into one of twelve types: objection, talking-point, sentiment, support-issue, and opportunity-pitch analysis; statistical query; general insight; comparative analysis; specific-conversation lookup; dataset metadata; greeting; and other. The classifier is grounded in dataset metadata. It extracts filter conditions by matching the question against the dataset's actual categorical vocabulary, so users never write filter syntax; it selects the data source, flags whether enterprise-knowledge grounding would improve the answer, and proposes a time grouping.

A router dispatches each question to one of four execution paths, each with an explicit timeout: the enriched columnar engine (570\,s), warehouse SQL (120\,s), email analysis (300\,s), or a hybrid mode that runs the columnar and SQL paths in parallel and merges results on a prioritized join key (partner, account, super-region, segment, then team). A resource guard rejects questions spanning more than eight analysis types with guidance to narrow scope, a deliberate protection against memory exhaustion in the serving tier (Section~\ref{sec:deployment}). Multi-turn context is maintained per user in a managed conversation-memory service with an in-process, token-bounded fallback, so follow-up questions (``and how does that look for APAC?'') resolve correctly across server restarts.

\subsection{Exact statistics with adaptive stratified sampling}
\label{sec:stats}

A strict division of labor governs response generation: \emph{the data engine computes; the LLM narrates}. Counts, percentages, averages, and distributions are computed exactly over the full dataset with vectorized dataframe operations and passed to the response model as facts to put in context, and the response prompt forbids recomputation. The intent is to remove the failure mode in which a model estimates statistics from excerpts; Section~\ref{sec:grounding} measures how far the generated text respects it.

Qualitative aggregation, such as summarizing objection themes, cannot place a million analyses in one context, so the engine samples adaptively, stratified by structural dimensions. The sample size scales logarithmically with corpus size,
\[
n_s = b + f \cdot \log_{10}(n / 3{\times}10^5),
\]
with a base and growth factor per analysis type (for objections, $b{=}4{,}000$ and $f{=}1{,}200$ per tenfold growth, capped at 15{,}000; for conversation flow, $b{=}2{,}000$ and $f{=}600$). Below the reference size of 300{,}000 conversations the base sample is used directly, and when a query spans several analysis types the smallest applicable sample governs.

\subsection{Warehouse SQL and email analysis}
\label{sec:sql}

Survey responses and account-manager emails reside in enterprise warehouse tables outside the enriched corpus. For these, the framework generates SQL from the natural-language question with iterative refinement: the LLM may inspect table schemas, execute a candidate query, and revise it based on the results, for up to six iterations. Safety is enforced outside the model, through \texttt{SELECT}-only validation with a blocked-keyword list, automatic injection of \texttt{LIMIT 10000}, redaction of PII from result sets, denial of known PII columns in the system prompt, and a ten-minute schema cache.

Query execution is delegated to a dedicated query-execution service, a separate process exposing schema-inspection and query-execution endpoints over HTTP, which alone holds the warehouse credentials (fetched from a secrets vault with automatic token refresh). The application never sees database credentials; on authentication expiry it requests a refresh from the service and retries.

Email threads are too numerous and too long for single-context analysis. The email path first computes quantitative metrics (volumes, response patterns) directly in code over up to 10{,}000 emails from a 90-day window, consistent with the division of labor in Section~\ref{sec:stats}. Qualitative analysis then proceeds hierarchically \citep[cf.][]{wu2021recursively}: the 500 most recent emails are partitioned into chunks of 50 (bodies capped at 600 characters), each chunk is analyzed by an LLM call with up to eight calls in parallel, chunk summaries are aggregated in groups of ten, and a final synthesis call produces the answer.

\subsection{An end-to-end example}
\label{sec:walkthrough}

Consider the question from Section~\ref{sec:intro}: \emph{``What are the main pricing objections from luxury properties in Asia-Pacific?''} The classifier labels the query as an objection analysis, selects the enriched corpus as the data source, and extracts two filter conditions by matching the question against the dataset's categorical vocabulary (property type and super-region). No transcript search is required, because objections were extracted at enrichment time. The router dispatches to the columnar engine. The engine filters the store to the matching conversations, computes exact counts and distributions over the structured fields of the objections column (categories, severities, resolution status), and draws a stratified qualitative sample across super-region, property type, team, and segment for theme summarization. The response model receives the exact statistics, the sampled excerpts, and the applied filters, and is instructed to narrate without recomputation. The answer therefore reports the dominant objection categories at their exact prevalence, illustrated by representative excerpts.

A follow-up question, \emph{``and how does that trend against their survey scores?''}, resolves \emph{their} through the conversation memory. It is classified as hybrid, executes the columnar path and a warehouse SQL query in parallel, and merges the two result sets on the prioritized join key before a single narrative is generated.

\section{Production Deployment}
\label{sec:deployment}

Table~\ref{tab:growth} traces the production dataset from the 200-conversation prototype of September 2025 to 1{,}590{,}076 conversations in August 2026, sampled monthly from a 74-version history. In the current version, 1{,}579{,}953 conversations (99.4\%) have parsed transcripts and 1{,}578{,}613 carry LLM analyses, and the corpus records 3{,}038{,}089 opportunities pitched and 616{,}178 captured. These figures, like the pipeline parameters of Table~\ref{tab:batchparams}, are read from production artifacts: dataset version metadata, batch-session state files, and deployed configuration.

The serving tier loads the full enriched dataset into memory (8.8\,GB as Parquet in the current version, larger when resident), so the application server runs a single worker with four threads. The request timeout is 600\,s, and the router's per-path timeouts bound each execution engine. The resource guard of Section~\ref{sec:classify} exists because a single over-broad question can otherwise exhaust worker memory.

The system runs on Kubernetes behind corporate single sign-on with role-based administrative gating; sessions persist to object storage across restarts, and secrets are mounted from a vault. Every LLM call is traced with its prompt, response, token usage, and cost, which is what made the evaluation of Section~\ref{sec:eval} possible without instrumenting the application further. Query telemetry lands in a relational analytics schema, and users can export any result to PDF, Word, Excel, or CSV.

\begin{table}[t]
\centering
\small
\begin{tabular}{lrr}
\toprule
\textbf{Version date} & \textbf{Conversations} & \textbf{Size} \\
\midrule
Sep 19, 2025 (prototype) & 200 & 2.2\,MB \\
Oct 22, 2025 & 91{,}015 & 217\,MB \\
Nov 13, 2025 & 378{,}352 & 942\,MB \\
Dec 17, 2025 & 876{,}764 & 2.03\,GB \\
Feb 17, 2026 & 1{,}142{,}404 & 2.64\,GB \\
Mar 20, 2026 & 1{,}260{,}742 & 2.91\,GB \\
Apr 30, 2026 & 1{,}417{,}255 & 4.06\,GB \\
May 31, 2026 & 1{,}398{,}095 & 4.77\,GB \\
Jun 28, 2026 & 1{,}382{,}456 & 5.18\,GB \\
Jul 27, 2026 & 1{,}413{,}942 & 6.14\,GB \\
Aug 24, 2026 & 1{,}590{,}076 & 8.81\,GB \\
\bottomrule
\end{tabular}
\caption{Growth of the production dataset: monthly samples from its 74-version history (Parquet size). Month-over-month decreases reflect data-cleanup operations.}
\label{tab:growth}
\end{table}

\section{Evaluation}
\label{sec:eval}

\subsection{Setup and data}
\label{sec:evalsetup}

We evaluated the query-time language components of the deployed system: question classification and routing, the grounding of numbers in generated answers, and latency. Every measurement is deterministic (no judge model) and was taken against the production deployment in September 2026. The primary scores are stored per example in the system's tracing platform; the intervals, the label-sensitivity scores, and the control analysis were computed offline from the same results and traces. The semantic retrieval layer was not active in the deployment during the evaluation period, so the results below do not exercise it.

Two question sets were used. A \emph{gold} set of 40 author-written questions was drafted to span the query taxonomy. A \emph{real} set was drawn from production telemetry: 150 distinct user questions were sampled, 37 were set aside as context-dependent follow-ups or ambiguous, and the remaining 113 were labeled. Labels for the real set were drafted by an LLM assistant following a written guide, and each was reviewed and approved by the author. Each question ran in a fresh conversation so that conversation memory could not influence classification. All 153 questions completed without error.

Two aspects of label provenance bear on how the results should be read. The labels come from a single reviewer, so no inter-annotator agreement is available. And sixteen labels, eight in each set, were revised before final scoring so that they follow the classifier's documented taxonomy: questions about capture or success rates and about record counts are statistical queries, explicit group comparisons are comparative analyses, and out-of-scope requests belong to the greeting path. The gold-set revisions were made after the gold run had been observed, and after revision the gold labels cover eleven of the twelve types (none is labeled \emph{other}). We therefore report every routing score under both the final and the original labels.

\subsection{Question understanding and routing}
\label{sec:routing}

Classification was scored in two ways. \emph{Analysis selection} asks whether the classifier's output drives the right computation (the analysis columns, aggregation, comparison dimensions, or transcript search that the question needs), which is what the router consumes. \emph{Exact type agreement} is the stricter comparison of the predicted label with the reference label. Twenty responses carry no classifier label. In the gold set, four greetings or out-of-scope requests and one schema question were answered by deterministic handlers and one question went to the email route. In the real set, twelve survey questions were served by the warehouse SQL route, one question by the email route, and one over-broad question was rejected by the resource guard of Section~\ref{sec:classify}. We checked from the responses that each of the twenty took the intended path; they count toward overall routing but not toward label agreement.

Table~\ref{tab:eval} reports the results with Wilson 95\% intervals. On real production questions the classifier selected the correct analysis for 93 of the 99 questions with a classifier label (93.9\%; interval 87.4--97.2) and agreed with the reference label on 85 (85.9\%; 77.7--91.4). Counting the fourteen questions without a classifier label, 107 of 113 (94.7\%; 88.9--97.5) were routed correctly. On the gold set, analysis selection was correct for all 34 classified questions and type agreement for 32. Under the original labels the scores are lower, most visibly on the small gold set (type agreement on 26 of 34 and analysis selection on 30 of 34) and by four to five points on the real set (81 and 88 of 99). The intervals are wide because the samples are small, and the real-set figures are the ones to rely on.

Table~\ref{tab:pertype} breaks exact agreement down by reference type for the real set. Agreement is highest for the types that dominate production use (sentiment 14 of 14, general insight 17 of 18, objections 29 of 32). The most frequent of the fourteen disagreements are statistical queries predicted as comparative analysis (three), opportunity-pitch analyses predicted as statistical queries (three), and comparative analyses predicted as objection analysis (two). In eight of the fourteen the predicted label still selects the same analysis, which is why analysis selection exceeds type agreement.

\begin{table*}[t]
\centering
\small
\setlength{\tabcolsep}{4pt}
\begin{tabular}{llcc}
\toprule
\textbf{Labels} & \textbf{Measure} & \textbf{Gold (40 questions)} & \textbf{Real (113 questions)} \\
\midrule
Final & Correct analysis selection & 34/34\ \ 100\%\ \ [89.8, 100] & 93/99\ \ 93.9\%\ \ [87.4, 97.2] \\
 & Exact type agreement & 32/34\ \ 94.1\%\ \ [80.9, 98.4] & 85/99\ \ 85.9\%\ \ [77.7, 91.4] \\
 & Routed correctly, all questions & 40/40\ \ 100\%\ \ [91.2, 100] & 107/113\ \ 94.7\%\ \ [88.9, 97.5] \\
\midrule
Original & Correct analysis selection & 30/34\ \ 88.2\%\ \ [73.4, 95.3] & 88/99\ \ 88.9\%\ \ [81.2, 93.7] \\
 & Exact type agreement & 26/34\ \ 76.5\%\ \ [60.0, 87.6] & 81/99\ \ 81.8\%\ \ [73.1, 88.2] \\
 & Routed correctly, all questions & 34/40\ \ 85.0\%\ \ [70.9, 92.9] & 102/113\ \ 90.3\%\ \ [83.4, 94.5] \\
\bottomrule
\end{tabular}
\caption{Routing results on the gold set and on real production questions (September 2026), with Wilson 95\% intervals in brackets. Analysis selection and type agreement are computed over the questions whose response carries a classifier label. \emph{Final} labels follow the classifier's documented taxonomy; \emph{original} labels are those assigned before the sixteen revisions described in Section~\ref{sec:evalsetup}.}
\label{tab:eval}
\end{table*}

\begin{table}[t]
\centering
\small
\begin{tabular}{lc}
\toprule
\textbf{Reference type} & \textbf{Agreement} \\
\midrule
Objection analysis & 29/32 \\
General insight & 17/18 \\
Sentiment analysis & 14/14 \\
Opportunity-pitch analysis & 10/13 \\
Statistical query & 9/12 \\
Comparative analysis & 4/6 \\
Talking-point analysis & 2/2 \\
Specific conversation & 0/1 \\
Greeting & 0/1 \\
\midrule
All classified questions & 85/99 \\
\bottomrule
\end{tabular}
\caption{Exact type agreement by reference type on the real set (final labels).}
\label{tab:pertype}
\end{table}

\subsection{Grounding of generated numbers}
\label{sec:grounding}

The rule that the engine computes and the LLM narrates has a measurable consequence: the numbers in an answer should be numbers the model was given. For each answer we located the final synthesis call in the query's trace and tested every number in the generated narrative against the numbers in that call's prompt, which carries the engine-computed statistics. Under the \emph{standard} rule a narrative number is supported if some prompt number equals it after rounding to the precision the narrative used, or lies within 0.5 of it; the \emph{strict} rule drops the absolute tolerance. Years are ignored, and ratios in the prompt may be narrated as percentages. The measure is traceability, not correctness. A traceable number is one the engine produced, and whether the columns the engine aggregates are themselves right is a separate question that this measure cannot answer.

The check covers answers produced by the columnar path, for which a synthesis trace exists: 138 of the 153 questions, of which 131 produced an answer containing numbers. Of 3{,}595 numeric claims, 3{,}565 (99.2\%) were supported under the standard rule and 3{,}543 (98.6\%) under the strict rule (Table~\ref{tab:grounding}); 108 and 96 of the 131 answers, respectively, contained no unsupported number. Because claims within one answer are not independent, we also resampled answers instead of claims. A cluster bootstrap over answers gives 95\% intervals of 98.8--99.5 for the standard rule and 98.0--99.0 for the strict rule.

A high support rate is informative only if unsupported numbers would be detected. Synthesis prompts contain many numbers (a median of 287 and a maximum of 2{,}459), so short numbers can match by coincidence, and prompts built over the same corpus share corpus-level statistics. As a control we scored each answer's numbers against the synthesis prompts of the other 130 answers. Under the standard rule, 40.7\% of claims are supported by a prompt that did not produce them. Restricting to claims written with at least three significant digits and applying the strict rule lowers this to 18.7\%, while the rate against the matching prompt on the same subset is 98.9\% (2{,}862 of 2{,}894). The measure therefore discriminates, but its absolute level overstates certainty for one- and two-digit numbers, which make up 701 of the 3{,}595 claims.

Of the 30 claims unsupported under the standard rule, six occur in gold-set answers. On inspection these are arithmetic over supplied values (regional totals and differences, sums of percentages), except for one that could not be reconstructed. The 24 in real-set answers were not individually inspected. Derived arithmetic departs from the narrate-only instruction, though less seriously than an invented figure would.

\begin{table}[t]
\centering
\small
\setlength{\tabcolsep}{4pt}
\begin{tabular}{llcc}
\toprule
\textbf{Claims scored} & \textbf{Rule} & \textbf{Own} & \textbf{Other} \\
\midrule
All (3{,}595) & standard & 99.2\% & 40.7\% \\
All (3{,}595) & strict & 98.6\% & 31.0\% \\
$\ge$3 digits (2{,}894) & standard & 99.4\% & 28.2\% \\
$\ge$3 digits (2{,}894) & strict & 98.9\% & 18.7\% \\
\bottomrule
\end{tabular}
\caption{Share of numeric claims in generated answers that are supported by the synthesis prompt that produced the answer (\emph{own}) and, as a control, by the synthesis prompts of the other 130 answers (\emph{other}). ``$\ge$3 digits'' restricts to claims written with at least three significant digits.}
\label{tab:grounding}
\end{table}

\subsection{Latency and production workload}
\label{sec:workload}

Server processing time over the 153 evaluation questions had a median of 55.9\,s and a 90th percentile of 113.0\,s (56.7\,s and 98.5\,s on the gold set; 55.5\,s and 115.4\,s on the real set). It is dominated by LLM synthesis, not data access.

Production telemetry from June to August 2026 records 341 questions from 27 users, of which 326 succeeded (95.6\%; interval 92.9--97.3), with a median processing time of 52.3\,s and a 95th percentile of 152.8\,s. Among the 326 successful questions, 302 (92.6\%) were served by the columnar engine, 19 (5.8\%) by warehouse SQL, 4 (1.2\%) by the email route, and 1 (0.3\%) by the hybrid mode; no route is recorded for the 15 failures. In the labeled real set, one question of 113 asked for a specific conversation, and the others asked for aggregates, themes, or comparisons. Both observations are consistent with the premise of the design: the workload over this corpus is analytical, and it is answered from the enriched columns.

\section{Discussion}
\label{sec:discussion}

Three tradeoffs shape the framework. The first is batch versus streaming enrichment. Batch-first processing halves token cost and decouples throughput from rate limits, at the price of hours of enrichment latency and the state machinery of Section~\ref{sec:enrichment}. For corpora where the tolerance for insight freshness is measured in days, which is true of most conversational business intelligence, the tradeoff favors batch.

The second is precompute versus retrieve. The framework's central bet is that schema-constrained offline extraction converts the dominant, aggregate query classes into exact structured computation and reserves semantic retrieval for the minority of pointwise queries. The workload observed in Section~\ref{sec:workload} is consistent with this bet. The architectural corollary is that retrieval should be an independent, configuration-gated layer, so that no aggregate answer depends on it. The bet also has a cost that should be stated plainly: errors made at extraction time are aggregated as if they were facts, which is why an extraction-accuracy audit is the most important missing piece of evidence.

The third is schema enforcement under model evolution. Constrained JSON outputs demand prompt-engineering investment up front, but they are the mechanism by which analyses produced by different model generations remain mutually aggregable, and by which LLM outputs can be published under a data contract at all.

\section{Conclusion}

We presented a framework for analytical question answering over hybrid enterprise data in which schema-constrained LLM extraction runs offline, in batch, with checkpointed state and guardrail-aware exclusion, and its outputs are stored as governed, versioned columns. A natural-language query layer classifies free-form questions, routes them across the enriched corpus, the enterprise warehouse, and email archives, and confines the LLM to narrating statistics computed by the data engine. In a production deployment that grew from 200 conversations to 1.59 million in under a year, the classifier selected the correct analysis for 93.9\% of labeled real questions and 99.2\% of numeric claims in generated answers were traceable to engine output. The evidence presented covers the query-time language components; establishing the accuracy of the extractions they rest on is the next step.

\section*{Limitations}

The evaluation covers the query-time language components and leaves three questions open. The first is extraction accuracy: whether the sentiment labels, objection categories, and other fields written by the offline pipeline are correct. The grounding result of Section~\ref{sec:grounding} shows that generated numbers come from the engine; it says nothing about whether the columns the engine aggregates are right. Measuring this requires human labels on a stratified sample of conversations, from at least two annotators with reported agreement, compared field by field with the stored columns. The framework makes that audit straightforward, since every analysis is stored beside its source transcript under a versioned prompt, but we have not carried it out. The second is end-to-end usefulness: we report no human judgment of whether complete answers are relevant and helpful. The third is comparison: no baseline system is evaluated, and in particular we do not compare against generating SQL directly over the enriched table.

The samples are small relative to the corpus. Routing is scored on 153 questions and grounding on 131 answers; the intervals in Section~\ref{sec:eval} reflect this, and the gold-set scores are sensitive to labeling conventions, as the two sets of scores in Table~\ref{tab:eval} show. Labels come from a single reviewer, with LLM-drafted labels for the real set. The grounding check covers answers from the columnar path only, and its absolute level is inflated for short numbers, as the control in Table~\ref{tab:grounding} shows.

The semantic retrieval layer was not active during the evaluation period, so its behavior is described but not evaluated; the admission gain reported in Section~\ref{sec:retrieval} was recorded while it was in operation. Prompt output structures are enforced by expected-output specifications and native JSON mode, without full machine-schema validation for most analysis types. Incremental growth is append-plus-deduplication, not watermark-based change capture. Findings derive from one company and one domain (B2B travel partner management). Planned work includes the extraction audit and usefulness study described above, evaluation of the retrieval layer, streaming enrichment for freshness-sensitive slices, and multimodal extension.

\section*{Ethical Considerations}

The system processes internal business conversations between company employees and lodging-partner representatives, recorded and used under the company's enterprise data-governance policies; no consumer data is analyzed. Personally identifiable information is filtered at three layers: conversations flagged by proactive PII and payment-card guardrails are excluded from LLM processing entirely and recorded in auditable exclusion lists, known PII columns are denied and result sets redacted in warehouse SQL, and enterprise guardrails apply at the LLM gateway. Access requires corporate single sign-on with role-based controls. The system produces analytical summaries to inform human decision-making; no analysis output is used for automated decisions about individuals.

\section*{Acknowledgment}

The author discloses that a large language model--based assistant was used to help draft, edit, and format this manuscript and to write the analysis scripts used in the evaluation. All system design, implementation, quantitative results, and technical claims originate from the production system described herein and were verified by the author against its artifacts; the author reviewed all generated text and takes full responsibility for the content of this paper.

\bibliography{atlas}

\end{document}